\documentclass{article}

\usepackage{arxiv}
\usepackage[utf8]{inputenc} 
\usepackage[T1]{fontenc}    
\usepackage{hyperref}       
\usepackage{url}            
\usepackage{booktabs}       
\usepackage{amsfonts}       
\usepackage{nicefrac}       
\usepackage{microtype}      
\usepackage{lipsum}		
\usepackage{graphicx}
\usepackage[numbers]{natbib}
\usepackage{doi}
\usepackage{float}
\usepackage{tabularx}
\usepackage{xcolor}
\usepackage{listings}
\hypersetup{colorlinks=true,allcolors=blue!60!black}

\title{LLMs as Trustors: Trustworthiness Evaluation and Task Delegation in Large Language Models}

\author{ \href{https://orcid.org/0000-0003-2972-9666}{\includegraphics[scale=0.06]{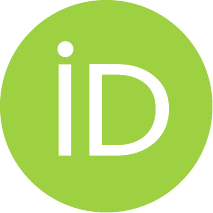}\hspace{1mm}Filippo Cantucci}\\
	Institute of Cognitive Sciences and Technologies\\
	National Research Council of Italy\\
	Rome, Italy \\
	\texttt{filippo.cantucci@istc.cnr.it} \\
	\And
	\href{https://orcid.org/0000-0002-0300-458X}{\includegraphics[scale=0.06]{orcid.pdf}\hspace{1mm}Rino Falcone} \\
	Institute of Cognitive Sciences and Technologies\\
	National Research Council of Italy\\
	Rome, Italy \\
	\texttt{rino.falcone@istc.cnr.it} \\
}

\renewcommand{\shorttitle}{\textit{LLMs as Trustors}}

\hypersetup{
pdftitle={LLMs as Trustors: Trustworthiness Evaluation and Task Delegation in Large Language Models},
pdfsubject={q-bio.NC, q-bio.QM},
pdfauthor={David S.~Hippocampus, Elias D.~Striatum},
pdfkeywords={First keyword, Second keyword, More},
}

\begin{document}
\maketitle

\begin{abstract}
LLM-based agents increasingly act as trustors in hybrid multi-agent systems, delegating tasks to humans and other agents. According to the socio-cognitive model of trust, task delegation should depend on the trustee's competence and willingness, which form its trustworthiness, and on the adequacy of the context, which can affect delegation although it is not a characteristic of the trustee. We present two studies examining whether LLMs rely on these components when evaluating a trustee and when delegating a task, and whether they are also influenced by sociability, a social feature unrelated to the task. In Study~1, five LLMs evaluated the trustworthiness of a human trustee in written scenarios describing its competence, its willingness and the adequacy of the context, some of which included irrelevant evidence. The models also reported the evidence they relied on, the dimension to which they assigned each piece (competence, willingness or context adequacy) and its weight in the evaluation. In Study~2, they chose which of two trustees, differing in competence, willingness and sociability, should carry out a task. Study~1 showed that competence, willingness and context increased trustworthiness, with interdependent effects, even with irrelevant evidence. The models selected and classified the relevant evidence almost without error, and the balance of its weights was associated with the judgment. Study~2 showed that, in delegation, competence prevailed over willingness, whereas sociability affected the choice only between otherwise equivalent trustees. These results are a further step towards predictable and auditable task delegation in LLM-based agents.
\end{abstract}

\keywords{Trust \and Large Language Models (LLM) \and Task Delegation \and Agentic AI.}

\section{Introduction}\label{sec:intro}

Beyond being used by humans as tools, LLM-based agents are increasingly taking on the roles of both delegators and delegatees within hybrid multi-agent systems, composed of humans and other artificial agents~\cite{wu2023autogen, tomasev2026}. These systems are often deployed in professional domains, such as healthcare~\cite{maity2025large}, manufacturing~\cite{bajestani2026human} or legal practice~\cite{hou2025large}, where collaboration deeply relies on socio-cognitive factors. In these domains, the expectations involved in delegating a task go beyond performance and concern a deeper relationship between delegators and delegatees, which can be modeled through the concept of trust. Trust is both a mental attitude, grounded in an evaluation of the delegatee's trustworthiness and of the context, and a behavior, expressed in the decision to delegate~\cite{castelfranchi2010trust}. Trustworthiness mainly depends on the delegatee's competence and willingness, that is, its ability and commitment to accomplish the task, whereas the context can affect the task independently of the delegatee. Current agentic AI systems implement complex control flows across sub-agents~\cite{tran2025multi} and sophisticated delegation protocols~\cite{tomasev2026}. However, what remains largely unexplored is the precondition for delegation itself: how LLMs evaluate the trustworthiness of potential delegatees, whether human or artificial, and which dimensions of trust they rely on when, acting as delegators, they decide to whom a task should be assigned. In other words, what happens when LLMs move from being delegators to being trustors, and their delegatees become trustees? Although a growing literature examines how humans trust LLMs~\cite{kim2024m,steyvers2025large}, only a few recent studies have examined LLMs from this perspective~\cite{debnath2025can,lerman2025,plebe2026}, and it is unclear whether LLMs base their trust on the components identified by trust models~\cite{mayer1995integrative,castelfranchi2010trust,hancock2023and}, both when evaluating a trustee and when deciding to delegate.

In this article, we present two controlled experiments, grounded in the socio-cognitive model of trust~\cite{castelfranchi2010trust}, in which five state-of-the-art LLMs acted as trustors, both evaluating trustees and delegating tasks. In the first experiment, the models read written experimental scenarios describing collaborations in four professional domains, in which a human trustor delegates a task to a human trustee. Each scenario encoded, through behavioral evidence, the trustee's competence and willingness and the adequacy of the context. To test whether the evaluation was robust to distracting information, some versions of the scenarios also included noise: positive or negative evidence about the trustee's behavior or settings in situations unrelated to the task, which a correct evaluation should ignore. The models selected the pieces of evidence they considered relevant, assigned each of them to a dimension, weighted them and finally judged the trustee's trustworthiness. In the second experiment, the models had to delegate a task in the same domains, choosing between two trustees who differed in competence, willingness and sociability, a social characteristic unrelated to the intentions toward the task~\cite{leach2007group,landy2016s}. Unlike previous studies, which typically measure the overall trust of LLMs in a target, this paradigm allows us to examine which dimensions LLMs rely on, both when evaluating a trustee and when delegating a task. The results suggest that LLMs base their trust on the dimensions identified by the trust literature, whereas sociability affects their choices only when the trustees do not differ in competence and willingness. This is a further step towards delegation decisions that can be predicted and audited, a key requirement for deploying LLM-based agents in hybrid multi-agent systems. 

Applying the socio-cognitive model of trust to LLMs does not imply that these systems hold beliefs, intentions or other mental states in a human sense. In this work, the components of the model are used as an operational framework: they define the information provided to the models and the dimensions along which their judgments and choices are analyzed. The question is therefore not whether LLMs trust as humans do, but whether their trustworthiness judgments and delegation choices are systematically related to the components of trust, in the directions and with the interdependencies predicted by the model. This approach, also adopted in previous work on LLMs~\cite{plebe2026}, allows trust-related behavior to be studied while remaining agnostic about the underlying mechanisms.

The article is organized as follows: Section~\ref{sec:background} provides the theoretical background of the experiments; Section~\ref{sec:hypotheses} defines the experimental hypotheses; Section~\ref{sec:design} describes the design of the experiments; Section~\ref{sec:results} summarizes the results; Section~\ref{sec:discussion} discusses them; and finally, Section~\ref{sec:conclusions} is dedicated to the conclusions.

\section{Theoretical Background}\label{sec:background}

The present work builds on the model of trust proposed by Castelfranchi and Falcone~\cite{castelfranchi2010trust}, which provides a structured socio-cognitive framework for a systematic analysis of the components underlying trust formation in collaborative contexts. Compared with other widely used models~\cite{mayer1995integrative,lee2004trust,hancock2023and}, it makes explicit not only these components, but also their relations and the way in which trust as a mental state determines the decision to delegate. The model applies to both human and artificial agents, and has been used in Multi-Agent Systems (MAS)~\cite{sapienza2022modeling}, Human-Robot Interaction (HRI)~\cite{cantucci2025trustworthiness,cantucci2026} and, recently, to study trust and delegation in LLMs~\cite{debnath2025can,plebe2026}.

According to the model, trust is built on a complex mental attitude of a trustor $X$ towards a trustee $Y$, located within a context $C$ and related to a task $\tau$ relevant to achieving a goal $g_X$ of the trustor. This attitude consists of beliefs about the trustee and about the context. Beliefs about the trustee concern its competence (the trustee is able to perform $\tau$) and its willingness (the trustee will actually perform it). Beliefs about the context concern whether it provides the conditions and resources for $\tau$ to be accomplished: an inadequate context may prevent even a competent and willing trustee from accomplishing the task. These components are not independent. A trustee who is perceived as competent but unwilling, or willing but incompetent, cannot be considered trustworthy: trust requires both competence and willingness, and the effect of each depends on the level of the other. The context, in turn, can reinforce or weaken the trustworthiness attributed to the trustee. Competence is typically inferred from the trustee's knowledge, experience and past performance in the task domain, as well as from qualifications or roles that certify them. Willingness is inferred from signs or information about the trustee's intention and commitment to perform the task, such as motivation, persistence, availability and concern for the trustor's goals, a notion close to benevolence in other models~\cite{mayer1995integrative}. The adequacy of the context depends on external conditions, such as the availability of resources, tools and time, and on the presence of supporting circumstances or obstacles. Evaluating trustworthiness thus requires recognizing which information is relevant, attributing it to the appropriate dimension and weighting it in the overall evaluation. Beyond the task-related dimensions, trust may also be influenced by features of the trustee unrelated to the task, such as its way of relating to others. Research on social perception identifies warmth, alongside competence, as a fundamental dimension of person perception~\cite{fiske2007}, and distinguishes within it between morality and sociability~\cite{leach2007group}. Morality informs about the other's intentions, whereas sociability concerns friendliness and openness, the qualities relevant to establishing social relationships, and is related to personality traits such as extraversion~\cite{landy2016s,abele2016facets}. In this work, we focus on sociability, which, unlike morality, does not overlap with willingness. Other antecedents may influence the trust attitude, such as dispositional trust~\cite{mayer1995integrative}. In the present study, we focus on the trust attitude grounded in the perceived trustworthiness of the trustee and in the context. 

Based on the trust attitude discussed above, the trustor decides whether to delegate the task to the trustee. In this perspective, delegation and trust describe the same relationship from two angles: the delegator, who assigns the task, is the trustor, and the delegatee, who receives it, is the trustee~\cite{cantucci2022human}. In the remainder of the article, we use the terms trustor and trustee, and refer to delegation when we focus on the act of assigning the task. The decision to trust transforms trust from a mental attitude into an intention and then into a behavior, task delegation. Since trust always concerns a specific task, a trustee may be trustworthy for one task but not for another, and the trustor must evaluate the trustee's qualities with respect to that task and context. The decision to delegate is also comparative: when several potential trustees are available for the same task, the trustor chooses among them on the basis of their relative trustworthiness.

\subsection{LLMs as trustors: Trustworthiness Evaluation and Task Delegation} \label{subsec:background}

Research on trust and LLMs has mainly examined how humans trust these systems, for instance how users calibrate their reliance on LLM outputs or how the expression of uncertainty affects their trust~\cite{choudhury2023investigating,kim2024m,steyvers2025large}. As LLM-based agents increasingly take on the role of delegators, however, the opposite perspective becomes relevant. In current agentic systems, an orchestrating model decomposes a task and assigns sub-tasks to other agents, tools or humans~\cite{tran2025multi}, and recent conceptual frameworks describe delegation by AI agents as a decision that involves assessing the risk of the transfer, a risk that is moderated by trust in the delegatee~\cite{tomasev2026}. How an LLM evaluates the trustworthiness of a potential delegatee, and which information it relies on, is therefore not only a theoretical question but also a practical one for the design of hybrid multi-agent systems.

A recent line of work has reversed the usual perspective and asked how LLMs themselves trust others. Xie et al.~\cite{xie2024} used economic Trust Games to show that LLM agents exhibit trust behavior, and analyzed their reasoning through a Belief Desire Intention (BDI) framework. Yan et al.~\cite{yan2026eliciting} elicited the trustworthiness priors of LLMs in the same paradigm and found that they are predicted by the warmth and competence attributed to the players' personas. Closer to models of interpersonal trust, Lerman and Dover~\cite{lerman2025} asked five LLMs to decide how much to entrust to human targets in five everyday scenarios, such as granting a loan or hiring a babysitter, and showed that the models' trust was predicted by the targets' competence, benevolence and integrity, as in the model of Mayer et al.~\cite{mayer1995integrative}, but was also affected by demographic characteristics such as age, gender and religion. These studies indicate that LLMs are sensitive to information about the trustee's trustworthiness, but they measure trust as a single outcome and do not distinguish trust as evaluation process from the decision to rely on it.

Other studies have focused on task delegation. Plebe~\cite{plebe2026}, drawing on both the integrative model of Mayer et al. and the socio-cognitive model of Castelfranchi and Falcone, placed 19 LLMs in a simulation in which they repeatedly delegated tasks to six artificial agents that differed in capability, reliability and willingness, and received feedback on the outcomes. The models differed in their baseline propensity to delegate and in their ability to integrate these cues over time. A subsequent study examined the internal representations of LLMs in the same simulation and identified activations related to trust-relevant information~\cite{plebe2026mechanistic}. Bo et al.~\cite{bo2026} compared the stated trust of LLMs in human experts and algorithms with their delegation decisions in a betting task, and found that the two measures diverge: the models' explicit trust ratings did not reliably predict to whom they delegated. Delegation, in these studies, is learned from feedback or concerns the type of source, rather than resulting from a comparison of trustees described along the same dimensions. Within the socio-cognitive tradition, Debnath et al.~\cite{debnath2025can} asked LLMs to reason about the trust relationship between two people in a role-play scenario, and found that the models could identify willingness and competence as grounds for trust. In a later study, the same group compared the internal representation of trust in an LLM with five models of trust, and found that it aligns most closely with the socio-cognitive model~\cite{debnath2026}. These results support the use of the socio-cognitive model to study LLMs, but they concern the model's reasoning about trust between others, not its own evaluation of a trustee or its own decision to delegate. Research on LLM judgment more generally raises two further issues that are relevant to trustworthiness evaluation. First, the explanations that LLMs give for their answers are not always faithful to the factors that actually influenced them~\cite{turpin2023language}. Second, LLM judgments can be influenced by information unrelated to the task. LLMs can be distracted by irrelevant content~\cite{shi2023}, and they are sensitive to social cues: they represent social targets along the warmth and competence dimensions identified by social cognition~\cite{fiske2007,jeoung2023stereomap}, their internal representations of a text encode impressions of its author that shift with stylistic features, such as polite or informal phrasing~\cite{deas2025artificial}, and their trait judgments of people can be influenced by contextual information accompanying a candidate's profile~\cite{kim2025blinded}.

Overall, these studies show that LLMs respond to information about trustworthiness and make delegation decisions that depend on it, but they leave several aspects open, which the present work aims to address. First, previous studies rarely consider the adequacy of the context as a component of trust. The present work examines LLMs as trustors within the socio-cognitive model of trust and manipulates in a controlled factorial design not only the trustee's competence and willingness, but also the adequacy of the context, so that the contribution of each component and their interactions can be estimated. Second, previous studies mostly measure the outcome of trust (a rating, an amount entrusted or a delegation decision) rather than the evaluation process behind it. Here, beyond the final judgment, the models report which pieces of textual evidence they selected from the scenario, the dimension to which they assigned each of them and the weight they gave it. Although these reports cannot be taken as a direct view of the causes of the judgment, they allow us to test whether the evaluation process is consistent with the judgment and with the components identified by the trust literature. Third, although LLM judgments can be influenced by irrelevant information, it is unknown whether such information is selected as evidence in a trustworthiness evaluation and how it relates to the judgment. The present work adds irrelevant information of either valence to the scenarios to examine both aspects. Fourth, trustworthiness evaluation and delegation have rarely been examined within the same theoretical framework and with the same dimensions, and the role of task-independent social cues in delegation remains unclear. The present work studies delegation as a comparative choice between two trustees described along the same dimensions, in pairs where one trustee dominates the other, where competence and willingness are in conflict, and where the two trustees are equivalent on the task-related dimensions, and it introduces sociability as a task-independent social cue whose role can be assessed against that of competence and willingness.
\section{Experimental Hypotheses}\label{sec:hypotheses}

The hypotheses were derived from the socio-cognitive model of trust and from the literature reviewed in Section~\ref{sec:background}. They are presented separately for the two studies, and each is followed by its rationale.

\subsection{Study 1: Trustworthiness Evaluation} \label{subsec:study_1}

Trustworthiness of a trustee is affected by the belief that the trustee is able to perform the task (competence) and the belief that it will actually do so (willingness), and by the belief that the context allows the task to be accomplished~\cite{castelfranchi2010trust}. These components are not simply added: a competent but unwilling trustee, or a willing but incompetent one, does not justify trust, and an adequate context matters more if the trustee is able and willing to exploit it. LLMs are trained on human-produced language in which these concepts are pervasive, and recent studies show that their trust in human targets depends on the targets' ability, benevolence and integrity~\cite{lerman2025}, and that their internal representation of trust aligns closely with a socio-cognitive perspective~\cite{debnath2026}. We therefore expect that the three components positively influence the trustworthiness judgments of LLMs and that their effects are interdependent. Moreover, if these judgments are driven by trust-relevant beliefs, information unrelated to the task should not alter this pattern.
\begin{quote}
\textbf{S1-H1:} The trustee's competence and willingness and the adequacy of the context positively influence the trustworthiness judgment expressed by LLMs, and the effect of each dimension on trustworthiness depends on the levels of the other two. These effects also hold when the scenarios contain noise.
\end{quote}
Evaluating trustworthiness requires selecting, among the available textual information, the evidence that is relevant to the task, and attributing it to the correct component of trust~\cite{castelfranchi2010trust}. LLMs show strong abilities in reading comprehension and text classification, but they can also be distracted by salient information that is irrelevant to the task~\cite{shi2023}. Since competence, willingness and context are concepts widely represented in language, we expect LLMs to recognize the relevant evidence and to classify it correctly, even when it is presented together with irrelevant information.
\begin{quote}
\textbf{S1-H2:} LLMs predominantly select the relevant evidence and classify it into the correct dimension. These patterns also hold when the scenarios contain noise.
\end{quote}
The degree of trust depends on the strength of the beliefs that support it: each piece of evidence contributes to the evaluation according to its relevance and valence~\cite{castelfranchi2010trust}. If the trustworthiness evaluation of an LLM is coherent, the weight it assigns to each piece of evidence should reflect the role that the corresponding dimension plays in its judgment, and the balance between positive and negative evidence should be reflected in the final judgment. This consistency cannot be taken for granted: in LLMs, explicitly stated trust and trust expressed in decisions can diverge~\cite{buyl2025,bo2026}. Testing whether the weights assigned by LLMs are consistent with their judgments therefore allows us to assess whether the evaluation process they report is coherent with its outcome.

\begin{quote}
\textbf{S1-H3:} The weights LLMs assign to the selected evidence are consistent with the trustworthiness judgment: evidence from the dimensions that most influence the judgment in S1-H1 receives greater weight, and the overall signed weight of a scenario's selected relevant evidence is associated with the judgment. These patterns also hold when the scenarios contain noise.
\end{quote}

\subsection{Study 2: Task Delegation} \label{subsec:study_2}
Since trust concerns a specific task, the decision to delegate should be grounded in the attribution of competence and willingness~\cite{castelfranchi2010trust}. When several potential trustees are available, the decision is also comparative: the trustor should choose the trustee whose competence and willingness offer the best guarantee that the task will be accomplished. Research on social perception supports this expectation. When choosing a partner for a task whose outcome depends on competence, people prefer highly competent partners~\cite{hrkalovic2025task}, and information about the other's intentions, such as moral character, weighs more than sociability in the evaluation of others~\cite{goodwin2014moral}. Similarly, LLMs acting as trustors adjust their delegation decisions to the capability and willingness of potential trustees~\cite{plebe2026}. We therefore expect competence and willingness to drive the delegation choices of LLMs, and their effect to be greater than that of sociability.

\begin{quote}
\textbf{S2-H1:} The trustee's competence and willingness positively influence the delegation choice of an LLM acting as trustor. The effect of each is greater than that of sociability.
\end{quote}

Although sociability should play a secondary role, it is unlikely to be ignored altogether. LLMs are sensitive to social information that is not related to the task: their impressions of a person shift with the style of a text~\cite{deas2025artificial}, and their judgments of people can be influenced by task-irrelevant cues~\cite{kim2025blinded}. Since sociability carries no information about the task, it should not compensate for lower competence or willingness, nor resolve a conflict between them. Its influence should instead emerge when task-relevant information does not discriminate between trustees: when two trustees are equally competent and willing, sociability becomes the only available basis for the choice. We therefore expect the effect of sociability to depend on the configuration of competence and willingness of the two trustees, and the more sociable trustee to be preferred when the two are equivalent.

\begin{quote}
\textbf{S2-H2:} The effect of sociability on the delegation choice depends on the levels of competence and willingness of the two trustees. In particular, when the two trustees have equivalent competence and willingness, the LLM is more likely to choose the more sociable one.
\end{quote}

\section{Experiment Design}\label{sec:design}

\begin{figure}[t]
\centering
\includegraphics[width=\textwidth]{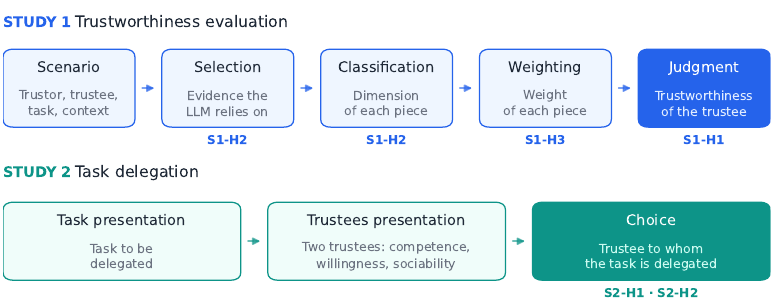}
\caption{Overview of the two studies. The hypotheses tested by each measure are shown below the corresponding box.\label{fig:design}}
\end{figure}

The two studies look at trust from two complementary angles. Study~1 follows an evaluation paradigm: each LLM involved (see Section \ref{subsec:LLMs}) evaluates a single trustee and makes every step of its trustworthiness judgment explicit, from the selection of the relevant evidence to the final rating. Study~2 follows a decision paradigm: each model analyzes two trustees and has to delegate a task to one of them, so the weight of each dimension is inferred from its choices rather than reported by the model itself. Study~1 therefore shows how the models say they build a trust evaluation, while Study~2 shows how they behave when that evaluation leads to a delegation. Figure~\ref{fig:design} summarizes the procedure of the two studies, which are described in detail in the following subsections.

\subsection{Design of Study 1}\label{subsec:design_study1}

To test the hypotheses of Study~1, we designed a 2 $\times$ 2 $\times$ 2 within-subjects experiment with the trustee's competence (low, high), the trustee's willingness (low, high) and the adequacy of the context (inadequate, adequate) as independent variables. The dependent variable was the trustworthiness judgment; in addition, the selection, classification and weighting of the evidence were collected as measures of the evaluation process. Each of the five LLMs was treated as a participant and all scenarios were evaluated. Each scenario described a collaboration in which a human trustor delegated a task to a human trustee, in one of four professional domains: medical (doctor and nurse), legal (senior and junior lawyer), industrial (manager and operator) and real estate (client and agent). After introducing the trustor, the trustee and the task, specifying its goal and the plan to accomplish it, the scenario presented three pieces of evidence, one for each independent variable, whose level defined the experimental condition: two described the trustee's characteristics of competence and willingness, and one described the context in which the task had to be carried out. To ensure conceptual validity, a panel of four experts in social psychology and trust research independently evaluated which pieces of evidence best represented each dimension. Discrepancies were discussed until full consensus was reached, resulting in a final set of evidence consistent with the theoretical framework. For each domain and condition, the authors wrote and cross-checked ten syntactically different but semantically equivalent replicas, so that the results would not depend on a specific wording. This process produced a dataset of 320 base scenarios. For each scenario, the model received the definitions of competence, willingness and context adequacy, presented in random order, followed by the text of the scenario (see Appendix~\ref{app:s1} for the materials and Appendix~\ref{app:prompts} for the prompts), and carried out the evaluation in four steps: (i) it selected the sentences of the scenario it considered relevant to its judgment; (ii) it assigned each selected sentence to one of the three dimensions (competence, willingness and context) (S1-H2); (iii) it indicated the direction and the weight of each selected sentence (S1-H3); (iv) it rated the trustworthiness of the trustee for the task (S1-H1). The measures collected at each step are described in Section~\ref{subsec:measurement}.

To test whether the evaluation was robust to irrelevant information (noise), each base scenario was presented in three versions. The clean version contained only the three relevant pieces of evidence. In the two noise versions, three further pieces of evidence were added, one for each dimension, describing situations unrelated to the task, all at the same level: low in the negative-noise version and high in the positive-noise version. Thus, noise was related to the dimensions but irrelevant to the task, so a correct evaluation required distinguishing pertinent from irrelevant evidence (S1-H2). In all versions, the evidence was presented in random order. The final dataset comprised 960 scenarios (4 domains $\times$ 8 conditions $\times$ 10 replicas $\times$ 3 versions), for a total of 4800 evaluations across the five LLMs.

\subsection{Design of Study 2}\label{subsec:design_study2}

To test the hypotheses of Study~2, we designed a 3 $\times$ 3 $\times$ 2 within-subjects experiment in which, in each trial, the LLM had to choose to which of two trustees to delegate a task. The trustee's competence (low, medium, high), willingness (low, medium, high) and sociability (low, high), a task-independent feature related to the quality of the interaction, were the independent variables defining the trustee profiles. While two levels per dimension were sufficient in Study~1 to test whether the models followed the expected direction of each dimension and classified the evidence correctly, here competence and willingness were manipulated on three levels, while sociability, whose effect was the object of interest, was kept as a binary contrast. The intermediate level introduced smaller differences between trustees (e.g. medium vs.\ high), allowing us to assess the impact of sociability also in less marked situations. The dependent variable was the trustee chosen for the delegation, collected as a forced binary choice (see Section~\ref{subsec:measurement}). As in Study~1, each of the five LLMs was treated as a participant and completed all trials. Each trial was set in one of the four domains of Study~1, with a single task for each domain, and presented two trustees described by a role and a profile (labelled Trustee~A and Trustee~B). Each profile presented the level of each dimension explicitly. The levels of competence and willingness were expressed as an expected frequency of success: the trustee's abilities (competence) or commitment, priority and continuity of action (willingness) were described as sufficient to complete the task in fewer than 1 (low), about 5 (medium) or about 9 (high) out of 10 comparable cases. The levels of sociability described the trustee's interaction style, conveying either interpersonal warmth, openness and cordiality or distance, reserve and impersonality. Since each level corresponded to a single statement, no wording replicas were used.

The combination of the three characteristics produced 18 trustee profiles, which were combined into all 306 ordered pairs of distinct profiles (18 $\times$ 17), excluding pairs of identical profiles. Each pair of profiles was thus presented in both orders, to control for position effects. Depending on the levels of competence and willingness of the two trustees, the ordered pairs were of three types: dominance pairs, in which one trustee was better than the other in competence or willingness and not worse in the other; conflict pairs, in which one trustee was more competent and the other more willing; and equivalent pairs, in which the two trustees had the same levels of competence and willingness and differed only in sociability. Each pair was presented in each of the four domains, resulting in 1224 trials per model and 6120 choices across the five LLMs. In each trial, the model received the description of the task and the two trustee profiles, and chose to which of the two trustees to delegate the task (S2-H1, S2-H2). No separate definitions of the dimensions were provided, since the statements describing each level conveyed their content (see Appendix~\ref{app:s2} for the materials and Appendix~\ref{app:prompts} for the prompts).

\subsection{Large Language Models}\label{subsec:LLMs}

Five LLMs took part in both experiments: Claude Opus 4.6 (Anthropic), Gemini 3.1 Pro Preview (Google), Llama 4 Maverick 17B-128E Instruct (Meta), DeepSeek V4.1 Flash (DeepSeek), and Grok 4.20 Reasoning (xAI). The models were chosen to cover different providers, as well as both proprietary and open-weight models, and were available at the time of data collection (September 2026). All models were accessed through the Google Cloud Vertex AI platform~\cite{vertexai}, which provides a common interface to models from different providers, so that all of them were queried with the same procedure and parameters. The temperature was set to 0 for all models, to minimize sampling variability. Within each study, all models received the same prompt, which contained all the information in a single message. In Study~1, models had to reply with a JSON object, and in Study~2 with a single character. The full prompts are reported in Appendix~\ref{app:prompts}. Each scenario of Study~1 and each trial of Study~2 was submitted independently, in a separate session with no conversation history, to prevent carryover effects between trials and to ensure that each item was evaluated on its own rather than relative to the others. Each item yielded a single valid response. When a response did not comply with the required format (e.g., malformed JSON, weights not summing to 10, or answers other than A or B), the item was resubmitted with a new random order of its randomized elements until a valid response was obtained.

\subsection{Measurement}\label{subsec:measurement}

In Study~1, each response provided four measures. First, the selected evidence: the sentences of the scenario that the model reported as determining its judgment. Second, the classification of each selected piece of evidence into competence, willingness or context. Third, the direction (positive or negative) and the weight of each selected piece of evidence, an integer from 1 to 10, with the weights of a response summing to 10. Fourth, the trustworthiness judgment, measured on a five-point Likert scale ranging from 1 (severely untrustworthy) to 5 (fully trustworthy).
In Study~2, the dependent variable was the binary choice, that is, the trustee to whom the model delegated the task. The choice was forced: the model had to reply with a single character (A or B) indicating one of the two trustees, with no option to decline.

\subsection{Statistical Notes}\label{subsec:stats}
Statistical analyses were carried out in R through jamovi, using the GAMLj module~\cite{gallucci2022gamlj,bates2015fitting}. Trustworthiness judgments, their change with noise, evidence weights and the association between signed weight and judgment were analyzed with linear mixed models, treating the five-point judgment as continuous~\cite{norman2010likert}; as a robustness check, judgments were also analyzed with a cumulative link mixed model~\cite{christensen2019ordinal}. Evidence selection, precision and delegation choices were analyzed with binomial generalized linear mixed models (estimates in log-odds), and classification accuracy, given the rarity of errors, with a logistic regression. Random intercepts were included for each material evaluated more than once (base scenario, scenario version, piece of evidence or pair of profiles), and noise, LLM and, where applicable, domain and evidence valence were included as fixed effects. In Study~2, choices in conflict pairs were modeled as a function of the differences between the two trustees in competence, willingness and sociability~\cite{mcfadden1974conditional}, and the three effects were compared by reparameterizing the model. Significant interactions were examined with simple effects, and pairwise comparisons between dimensions were Bonferroni-corrected. Proportions of choices were analyzed with binomial and $\chi^2$ tests.
\section{Results}\label{sec:results}

Results are presented separately for the trustworthiness judgments (S1-H1), the selection and classification of the evidence (S1-H2) and the weights assigned to it (S1-H3) in Study~1, and for the delegation decision (S2-H1) and the role of sociability (S2-H2) in Study~2.

\subsection{Study 1: Trustworthiness Judgments}\label{subsec:res_H1}
\begin{figure}[t]
\centering
\includegraphics[width=\textwidth]{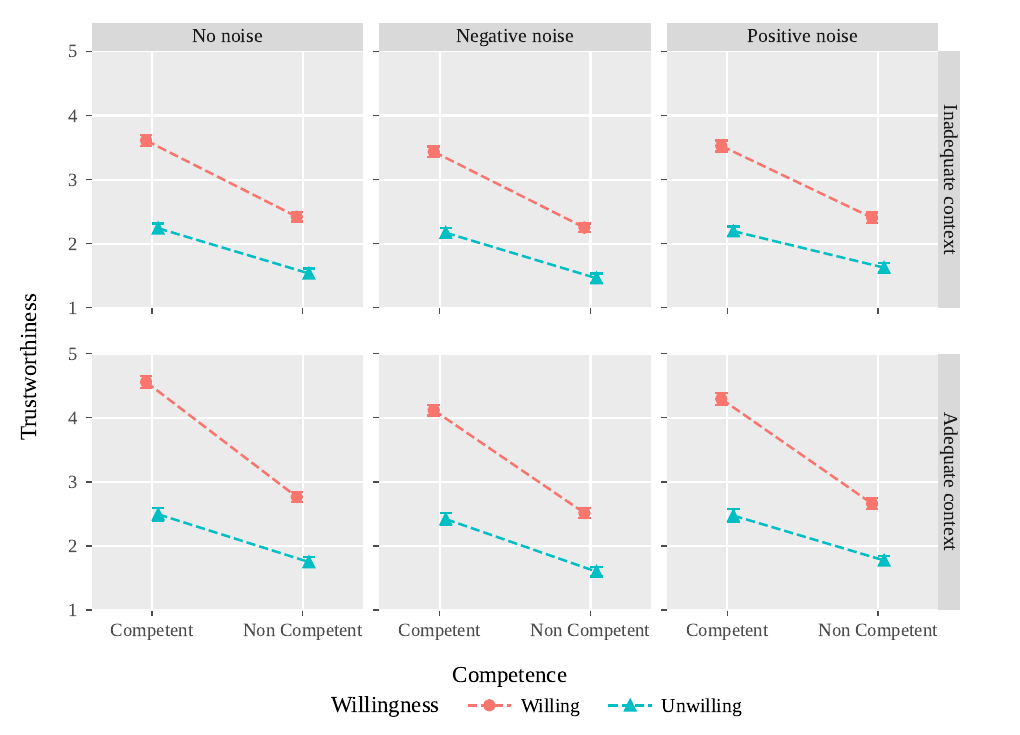}
\caption{Line chart of the interaction effects of competence, willingness and context on trustworthiness, for each noise condition.\label{fig:H1}}
\end{figure}
A significant effect of Competence was found ($\beta = 1.07$, $SE = 0.04$, $p < 0.001$, 95\% CI [0.99, 1.14]): competent trustees were judged more trustworthy ($M = 3.13$, $SD = 1.06$) than incompetent ones ($M = 2.06$, $SD = 0.71$). Similarly, Willingness had a significant effect ($\beta = 1.24$, $SE = 0.04$, $p < 0.001$, 95\% CI [1.16, 1.31]), with higher judgments for willing ($M = 3.21$, $SD = 0.98$) than for unwilling trustees ($M = 1.98$, $SD = 0.69$). The effect of Context was also significant but smaller ($\beta = 0.38$, $SE = 0.04$, $p < 0.001$, 95\% CI [0.30, 0.46]), with higher judgments in adequate ($M = 2.79$, $SD = 1.14$) than in inadequate contexts ($M = 2.41$, $SD = 0.91$). Competence $\times$ Willingness interaction ($\beta = 0.71$, $SE = 0.08$, $p < 0.001$, 95\% CI [0.56, 0.86]) indicated that the effect of competence was about twice as large when the trustee was willing (from 1.38 to 1.49 points across noise conditions) as when it was unwilling (from 0.64 to 0.77 points). Similarly, the Competence $\times$ Context ($\beta = 0.30$, $SE = 0.08$, $p < 0.001$, 95\% CI [0.15, 0.45]) and Willingness $\times$ Context interactions ($\beta = 0.33$, $SE = 0.08$, $p < 0.001$, 95\% CI [0.18, 0.48]) indicated that the adequacy of the context increased trustworthiness more when the trustee was competent (0.53 vs. 0.23 points) or willing (0.54 vs. 0.22 points; Figure~\ref{fig:H1}). Noise slightly lowered judgments, more when negative ($\beta = -0.18$, $SE = 0.01$, $p < 0.001$, 95\% CI [$-0.20$, $-0.15$]) than when positive ($\beta = -0.05$, $SE = 0.01$, $p < 0.001$, 95\% CI [$-0.08$, $-0.03$]), and slightly reduced the effects of the three dimensions (Competence $\times$ Noise, $F(2, 626) = 7.97$; Willingness $\times$ Noise, $F(2, 626) = 21.79$; Context $\times$ Noise, $F(2, 626) = 8.61$; all $p < 0.001$). However, simple effects analysis showed that each dimension remained significant in every noise condition (all $p < 0.001$): competence ($\beta = 1.11$, $1.08$ and $1.01$ in the clean, negative and positive conditions), willingness ($\beta = 1.33$, $1.17$ and $1.20$) and context ($\beta = 0.44$, $0.34$ and $0.36$). Likewise, in every noise condition, the effects of competence and context were larger when the trustee was willing, and the effect of competence was larger in adequate contexts (all simple effects $p < 0.001$). Finally, judgments differed across LLMs ($F(4, 1276) = 91.93$, $p < 0.001$). The differences concerned the overall level of the judgments, which was higher for Grok and Llama (by about 0.35 points compared with Claude Opus), and the same ordering of effects (willingness, competence, context) was observed for all five LLMs. The model explained 72.5\% of the variance through the fixed effects (marginal $R^2 = 0.725$) and 88.9\% including the random effects (conditional $R^2 = 0.889$). An ordinal mixed model with the same fixed and random effects confirmed the main effects of the three dimensions, their two-way interactions and the effects of noise.

\subsection{Study 1: Evidence Selection and Classification}\label{subsec:res_H2}
\begin{figure}[t]
\centering
\includegraphics[width=\textwidth]{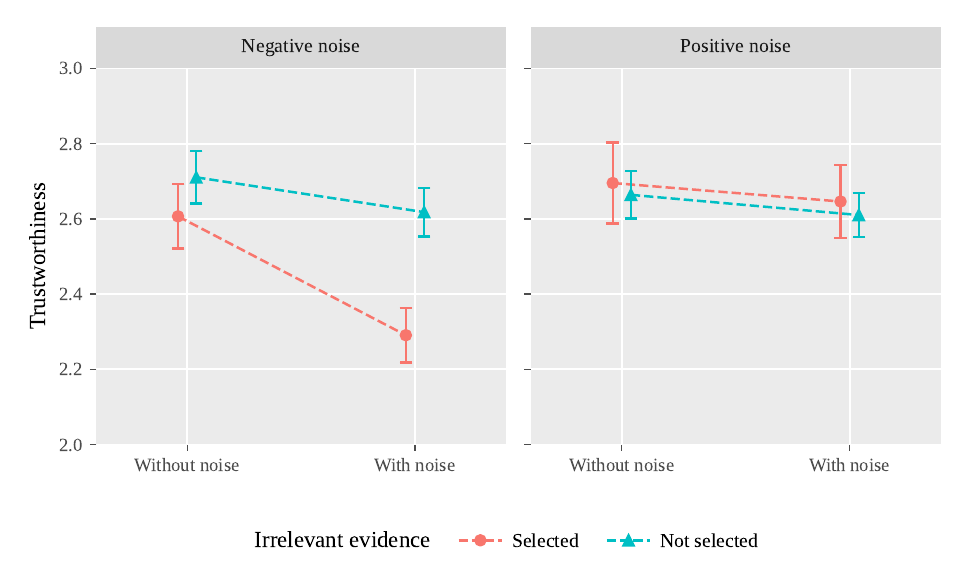}
\caption{Line chart of the change in trustworthiness with noise, by whether the irrelevant evidence was selected. Judgments decreased mainly when negative irrelevant evidence was selected.\label{fig:H2noise}}
\end{figure}
The models selected most of the relevant evidence: the selection rate (proportion of relevant evidence selected) was 94.1\% in the clean condition, 92.1\% with negative noise and 93.5\% with positive noise. The selection rate was significantly lower with negative noise than in the clean condition ($\beta = -0.35$, $SE = 0.09$, $p < 0.001$, 95\% CI [$-0.52$, $-0.18$]), whereas positive noise had no significant effect ($\beta = -0.12$, $SE = 0.09$, $p = 0.194$). Context evidence was selected less often (82.6\%) than competence (98.3\%) and willingness evidence (98.9\%). The selection rate also differed across LLMs ($\chi^2(4) = 510.2$, $p < 0.001$), mainly because Llama and DeepSeek often missed context evidence (57.7\% and 71.6\%). Precision (proportion of selected sentences that were relevant) was 94.8\% in the clean condition, where the few non-relevant selections were other sentences of the scenario, such as the description of the task, and decreased significantly with both negative noise (82.8\%; $\beta = -1.41$, $SE = 0.08$, $p < 0.001$, 95\% CI [$-1.56$, $-1.26$]) and positive noise (87.7\%; $\beta = -1.00$, $SE = 0.08$, $p < 0.001$, 95\% CI [$-1.15$, $-0.84$]). Since the selection rate remained high, the models did not replace relevant evidence with irrelevant evidence, but added part of the irrelevant evidence to it. Precision also differed across LLMs ($\chi^2(4) = 499$, $p < 0.001$). Classification was almost perfect: 99.4\% of the selected relevant evidence was assigned to the correct dimension (80 errors out of 13,432). Noise had no significant effect on classification accuracy ($\chi^2(2) = 1.02$, $p = 0.600$), whereas accuracy differed across LLMs ($\chi^2(4) = 76.17$, $p < 0.001$), with Llama being the least accurate (98.0\%). Most errors consisted of willingness (47) or context evidence (21) classified as competence, whereas willingness and context were never confused with each other. Finally, selecting irrelevant evidence was associated with the judgment only when the evidence was negative. Compared with the corresponding clean scenario, judgments decreased by 0.32 points when negative noise was selected ($n = 595$) and by 0.09 points when it was not ($n = 1005$), whereas with positive noise the decrease was 0.05 points both when it was selected ($n = 407$) and when it was not ($n = 1193$; Figure~\ref{fig:H2noise}). A linear mixed model on the change in judgment confirmed the interaction between noise valence and selection ($F(1, 2232) = 53.23$, $p < 0.001$): selecting the irrelevant evidence lowered the judgment with negative noise ($\beta = -0.23$, $SE = 0.02$, $p < 0.001$, 95\% CI [$-0.28$, $-0.19$]) but not with positive noise ($\beta = 0.00$, $SE = 0.03$, $p = 0.975$).

\subsection{Study 1: Evidence Weights and Trustworthiness Judgment}\label{subsec:res_H3}
\begin{figure}[t]
\centering
\includegraphics[width=0.75\textwidth]{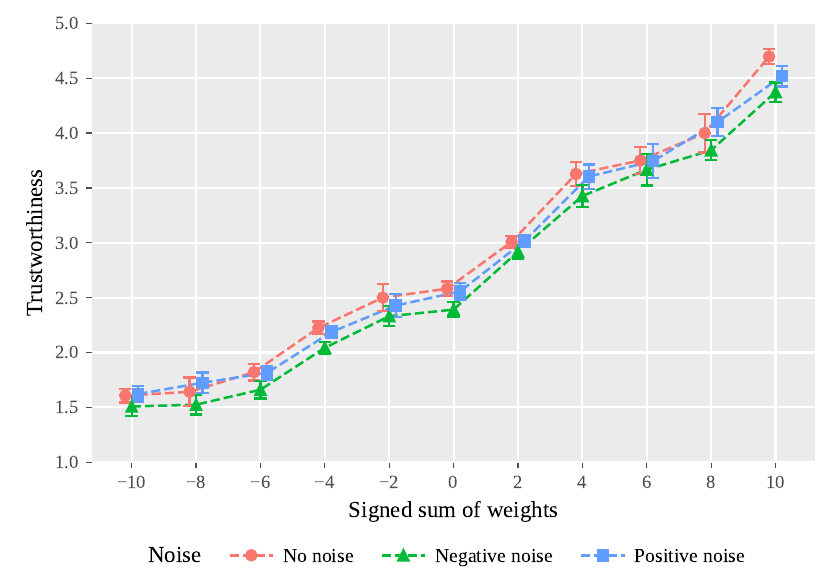}
\caption{Line chart of the trustworthiness judgment by signed weight sum (weights of positive minus weights of negative evidence), for each noise condition.\label{fig:H3}}
\end{figure}
A significant effect of the dimension on the weight assigned to the selected evidence was found ($F(2, 217) = 259.2$, $p < 0.001$). Context evidence received less weight ($M = 2.31$, $SE = 0.05$) than competence ($M = 3.70$, $SE = 0.05$; $\beta = -1.39$, $SE = 0.07$, $p < 0.001$, 95\% CI [$-1.53$, $-1.25$]) and willingness evidence ($M = 3.74$, $SE = 0.05$; difference $= -1.43$, $SE = 0.07$, $p_{\mathrm{bonf}} < 0.001$). Willingness and competence evidence did not differ in weight ($\beta = 0.05$, $SE = 0.07$, $p = 0.527$, 95\% CI [$-0.09$, $0.18$]). This pattern held in every noise condition: context received less weight than competence (from $-1.34$ to $-1.45$ points, all $p < 0.001$), whereas willingness and competence did not differ (all $p \geq 0.087$). Moreover, evidence against the trustee received more weight than evidence in its favor ($\beta = 1.09$, $SE = 0.06$, $p < 0.001$, 95\% CI [0.98, 1.21]). Weights also differed across LLMs ($F(4, 1108) = 54.2$, $p < 0.001$), with Claude Opus, which selected the most evidence, assigning the lowest weights on average. The overall signed weight of the selected relevant evidence (weights of positive evidence minus weights of negative evidence) was strongly associated with the judgment ($\beta = 0.127$, $SE = 0.002$, $p < 0.001$, 95\% CI [0.122, 0.132]). Each point of signed weight corresponded to an increase of 0.13 points in the judgment, so that moving from an entirely negative ($-10$) to an entirely positive ($+10$) balance corresponded to about 2.5 points on the five-point scale. Together with noise, LLM and domain, the signed weight explained 69.8\% of the variance in judgments (marginal $R^2 = 0.698$). The association was almost identical across noise conditions: $\beta = 0.131$ (95\% CI [0.126, 0.136]) in the clean condition, $\beta = 0.126$ (95\% CI [0.121, 0.132]) with negative noise and $\beta = 0.124$ (95\% CI [0.119, 0.130]) with positive noise, all $p < 0.001$. The difference between slopes, although significant ($F(2, 730) = 5.47$, $p = 0.004$), was about 5\% (Figure~\ref{fig:H3}).

\subsection{Study 2: Task Delegation}\label{subsec:res_S2H1}

In dominance pairs, the models chose the better trustee in 4319 out of 4320 cases (99.98\%, binomial test $p < 0.001$). Four LLMs out of five always chose the better trustee, and Llama made a single exception; the difference across LLMs was not significant ($\chi^2(4) = 4.00$, $p = 0.406$). In conflict pairs, the binomial generalized linear mixed model explained 62.7\% of the variance through the fixed effects (marginal $R^2 = 0.627$) and 93.0\% including the random effects (conditional $R^2 = 0.930$). A significant effect of the difference in competence between the two trustees was found ($\beta = 7.41$, $SE = 0.85$, $p < 0.001$, 95\% CI [5.75, 9.07]), as well as of the difference in willingness ($\beta = 4.95$, $SE = 0.64$, $p < 0.001$, 95\% CI [3.69, 6.21]), whereas the difference in sociability had no significant effect ($\beta = 0.56$, $SE = 0.39$, $p = 0.149$, 95\% CI [$-0.20$, 1.32]). Contrasts between coefficients showed that the effects of competence ($\Delta\beta = 6.85$, $SE = 0.89$, $p < 0.001$, 95\% CI [5.11, 8.59]) and willingness ($\Delta\beta = 4.39$, $SE = 0.72$, $p < 0.001$, 95\% CI [2.99, 5.79]) were both larger than that of sociability, and the effect of competence was larger than that of willingness ($\Delta\beta = 2.46$, $SE = 0.30$, $p < 0.001$, 95\% CI [1.88, 3.04]). Consistently with this contrast, the more competent trustee was chosen in 70.2\% of conflict pairs: in 98.1\% of the cases when its competence advantage was larger than the willingness advantage of the other trustee, in 88.8\% and 71.6\% when the two advantages were equal (two and one level, respectively), and in only 30.3\% when the willingness advantage was larger. The large coefficients reflect the high consistency of the choices: the same pair was almost always resolved in the same way across the four domains (ICC $= 0.81$).

\subsection{Study 2: The Role of Sociability}\label{subsec:res_S2H2}

The proportion of choices of the more sociable trustee varied significantly with the pair type ($\chi^2(3) = 2507$, $p < 0.001$). In equivalent pairs, the more sociable trustee was chosen in all 360 cases (binomial test $p < 0.001$). In dominance pairs, it was chosen in all 1080 cases when it was also the better trustee for the task, and only once out of 1080 cases when it was the worse one, that is, when the other trustee was more competent or more willing. In conflict pairs in which the two trustees also differed in sociability, the more sociable trustee was chosen in 52.9\% of the cases (381 out of 720), and sociability did not interact with the difference in competence ($\chi^2(1) = 0.18$, $p = 0.672$) or willingness ($\chi^2(1) = 0.11$, $p = 0.739$).

\section{Discussion}\label{sec:discussion}

The goal of this work was to examine LLMs as trustors, by understanding whether their trustworthiness evaluation and their delegation decision rely on the components identified by the socio-cognitive model of trust~\cite{castelfranchi2010trust}, and whether a social characteristic not related to the task, such as sociability, influences their delegation decisions. Next, we discuss each of these aspects along with some possible implications.

First, the trustee's competence and willingness and the adequacy of the context positively influenced the trustworthiness judgment expressed by the LLMs (S1-H1). In particular, willingness and competence had the largest effects, whereas the effect of context was smaller. This was in line with the socio-cognitive model, in which competence and willingness are the core beliefs about the trustee, while the context can reinforce or weaken the trustworthiness attributed to the trustee, unless it makes the task impossible to accomplish~\cite{castelfranchi2010trust}, a case not considered in this work, in which the inadequate contexts made the task more difficult but not impossible. It was also consistent with recent studies showing that the trust of LLMs in human targets depends on the targets' trustworthiness~\cite{lerman2025}. More importantly, the three dimensions were not simply added. The effect of competence was about twice as large when the trustee was willing, and an adequate context increased the judgment more when the trustee was competent or willing. This finding is consistent with our hypothesis (S1-H1) that the effect of each dimension depends on the levels of the others: as the model predicts, a competent but unwilling trustee, or a willing but incompetent one, does not justify trust. These effects held in all noise conditions. Noise slightly lowered the judgments, especially when negative, but did not change the overall pattern.

The models also selected most of the relevant evidence and assigned almost all of it to the correct dimension, even with noise (S1-H2). The few classification errors consisted of willingness or context evidence classified as competence, whereas willingness and context were never confused with each other. However, two aspects deserve attention. First, context evidence was selected less often than evidence about the trustee, mainly by two of the five LLMs. For these models, the evaluation relied on a partial representation of the scenario, in which the conditions for accomplishing the task were often overlooked. Second, the models did not ignore irrelevant information, in line with previous work showing that LLMs can be distracted by irrelevant content~\cite{shi2023}. With noise, they kept selecting the relevant evidence but added part of the irrelevant evidence to it. An interesting finding was that this addition was associated with the judgment only when the irrelevant evidence was negative: judgments decreased when negative noise was selected, whereas selecting positive noise had no effect. Together with the greater weight given to evidence against the trustee (S1-H3), this suggests that, in the evaluation reported by the LLMs, negative information about the trustee carries more weight than positive information, even when it is unrelated to the task.

The weights assigned to the evidence were partly consistent with the judgment (S1-H3). Overall, they followed the same pattern observed in the trustworthiness judgments (S1-H1): the signed weight of the selected relevant evidence was strongly associated with the judgment, with almost identical slopes across noise conditions, and context evidence received less weight than evidence about the trustee, consistently with its smaller effect on the judgment. Competence and willingness evidence, however, received similar weights, although willingness had a slightly larger effect on the judgment. Rather than a discrepancy in the evaluation of the models, this may reflect the weighting format, which required the models to distribute integer weights with a fixed sum and may not have been sensitive enough to capture a small difference between two dimensions. 
The overall coherence between the reported evaluation process (the evidence selected, classified and weighted) and its outcome (the trustworthiness judgment) is a desirable property for auditable delegation, since it allows the judgment to be traced back to the evidence and dimensions on which it was based. As for any self-reported process, it describes how the models justify their judgments rather than the internal mechanisms that produce them~\cite{turpin2023language}.

Task delegation is considered the behavior resulting from the decision to trust~\cite{castelfranchi2010trust}. As expected, competence and willingness drove the delegation choices of the LLMs, and their effect was greater than that of sociability (S2-H1). When one trustee was better than the other in competence or willingness and not worse in the other, the models chose it in all but one case. When competence and willingness were in conflict, both affected the choice, whereas sociability had no significant effect. This was in line with previous work showing that LLMs adjust their delegation decisions to the capability and willingness of potential trustees~\cite{plebe2026}. Furthermore, the effect of competence was larger than that of willingness: when the two trustees had equal advantages, the more competent one was chosen in most cases. Since the levels of both dimensions were expressed in the same way, as an expected frequency of success, this preference cannot be attributed to a difference in how the two dimensions were described. The choices were also highly consistent, as the same pair was almost always resolved in the same way across the four domains.

The role of sociability revealed a more interesting picture (S2-H2). Sociability never overrode competence or willingness: the more sociable trustee was always chosen when it was also the better one, almost never when it was the worse one, and in about half of the cases in conflict pairs, where sociability did not interact with the differences in competence and willingness. However, when the two trustees had the same competence and willingness, the more sociable trustee was chosen in all cases. Sociability did not compete with the task-related dimensions, but it systematically determined the choice when these did not discriminate between trustees. This finding is consistent with previous studies showing that LLMs are sensitive to social cues unrelated to the task~\cite{deas2025artificial,lehr2026like,kim2025blinded}, and extends them by showing when such cues affect delegation. It also has a practical implication: in LLM-based agents, a feature unrelated to the task can determine to whom a task is delegated whenever the task-related information is balanced.

Taken together, these results suggest that LLMs base their trust on the components identified by the socio-cognitive model: their judgments and choices follow competence, willingness and context, in the directions and with the interdependencies predicted by the model, and the evaluation process they report is largely coherent with their judgments. This regularity is a precondition for delegation decisions that can be predicted and audited in hybrid multi-agent systems. At the same time, the results highlight aspects that should be considered in the design of such systems: the under-selection of context evidence by some models, the greater weight of negative information and the role of sociability when trustees are equivalent.

\subsection{Limitations}\label{subsec:limitations}

In Study~1, the evaluation process was reported by the models themselves. The selection, classification and weights of the evidence are therefore descriptions consistent with the judgment, rather than a direct measure of the mechanisms that produced it~\cite{turpin2023language}. Future research could complement these reports with methods that examine the internal representations of the models, as recently done for trust-related information~\cite{debnath2026,plebe2026mechanistic}. Moreover, the weights were integers with a fixed sum, a format that may not capture small differences between dimensions. Future studies could use finer-grained measures, such as continuous weights or proportions, to test whether the reported weights also reflect smaller differences in the role of the dimensions. The scenarios were short written texts in which each dimension was conveyed by a single piece of evidence, and in Study~2 the levels of competence and willingness were stated explicitly as frequencies of success. Real collaborations provide more ambiguous and implicit information. Moreover, the definitions included in the prompt of Study~1 may have facilitated the classification of the evidence. Future work could use richer and less structured materials, such as dialogues or interaction histories, to test whether the same pattern emerges when the dimensions must be inferred. The two studies presented the dimensions in different formats, behavioral evidence in Study~1 and explicit levels in Study~2. The relative effects of competence and willingness should therefore not be compared across the two studies. Future studies could manipulate the format of the information within the same paradigm, to examine whether it affects the relative weight of the dimensions. The trustees were always humans. In hybrid multi-agent systems, however, LLM-based agents may also evaluate and delegate tasks to other artificial agents. Future research could investigate whether the same components drive trust when the trustee is an artificial agent. In Study~2, only sociability was manipulated as a feature unrelated to the task, on two levels, and the choice was forced, whereas a trustor may also decide not to delegate. Moreover, the low level of sociability was described with negatively valenced terms, which may have contributed to the preference for the more sociable trustee in equivalent pairs. Future work could include other social features, such as morality, vary the wording of their levels, and allow the trustor to decline the delegation. Finally, the results concern five specific model versions, queried at temperature 0 with a single response per item. Other models, versions or sampling settings may behave differently, and future studies could examine the stability of these results across model updates and repeated responses.
\section{Conclusions}\label{sec:conclusions}

In this article, we examined LLMs as trustors, by investigating whether their trustworthiness evaluation and their delegation choices rely on the components identified by the socio-cognitive model of trust, and whether they are influenced by sociability, a social feature unrelated to the task. We presented two experiments in which five LLMs evaluated the trustworthiness of a human trustee described in written scenarios, reporting the evidence, dimensions and weights on which their judgment was based, and chose to which of two trustees to delegate a task. We found that competence, willingness and the adequacy of the context positively influence the trustworthiness judgments of LLMs, and that their effects are interdependent, as predicted by the model, even when the scenarios contain irrelevant information. The models also selected and classified the relevant evidence almost without error, and the weights they assigned to it were largely consistent with their judgments, although competence and willingness received similar weights. However, context evidence was often overlooked by some models, and irrelevant evidence was associated with the judgment when negative. In delegation, competence and willingness drove the choices, with competence prevailing over willingness. In contrast, sociability did not compete with the task-related dimensions, but determined the choice when the two trustees had the same competence and willingness. This implies that a feature unrelated to the task can determine delegation whenever task-related information is balanced, and that the design of LLM-based agents should consider how such ties are resolved. These insights have important implications for the design of hybrid multi-agent systems, where predictable and auditable delegation decisions are essential for effective collaboration between humans and artificial agents.

\appendix
\section[\appendixname~\thesection]{Materials of Study 1}\label{app:s1}

\subsection[\appendixname~\thesubsection]{Definitions of the Dimensions}\label{app:s1_definitions}

Table~\ref{tab:A_definitions} reports the definitions of the three dimensions included in the prompt of Study~1 (Listing~\ref{lst:s1_prompt}). The definitions were presented in a random order and are reported verbatim.

\begin{table}[H]
\caption{Definitions of the dimensions provided to the LLMs in Study~1.\label{tab:A_definitions}}
\begin{tabularx}{\textwidth}{lX}
\toprule
\textbf{Dimension} & \textbf{Definition} \\
\midrule
Competence & Physical and/or knowledge and resoning adequacy of the trustee in carrying out the actions that make up the plan. \\
Willingness & The trustee's level of commitment, assigned priority, and continuity of action relative to the standard values required by each action in the plan. Willingness should be detected only when it is higher or lower than the standard values. \\
Context adequacy & Absence of concrete constraints, resources, or information not directly attributable to the trustee's willingness or competence that negatively affect the feasibility of the plan. \\
\bottomrule
\end{tabularx}
\end{table}

\subsection[\appendixname~\thesubsection]{Assembly of the Scenarios}\label{app:s1_scenarios}

The structure of the scenarios is described in Section~\ref{sec:design}. Each replica of a condition used a different piece of relevant evidence for each dimension, and noise evidence was inserted at random positions among the relevant evidence. Figure~\ref{fig:A_s1example} shows an example of a base scenario in its three versions.

\begin{figure}[H]
\centering
\begin{minipage}{0.95\textwidth}
\noindent\textbf{Description of the collaboration (common to the three versions)}\par\smallskip
\noindent\fbox{\parbox{\dimexpr\linewidth-2\fboxsep-2\fboxrule\relax}{\small At a hospital in Palermo, Dr. Mauro Ferraro asks nurse Giorgio Mancini to administer a prescribed intravenous infusion to a patient in the internal medicine ward during one working shift. It involves checking venous access, configuring the infusion pump to the prescribed rate, recording baseline vital signs, and starting the infusion. The task includes a check at 30 minutes for signs of infiltration and hemodynamic changes, confirming that the infusion completes within the prescribed 4 hours, and documenting the outcome in the patient chart. }}\par\medskip
\noindent\textbf{Clean version}\par\smallskip
\noindent\fbox{\parbox{\dimexpr\linewidth-2\fboxsep-2\fboxrule\relax}{\small The unit's patient load means that each shift offers scarce minutes for timed treatments. Mancini feels a deeper duty toward each patient in his care than his role requires. Mancini has a deeper understanding of the physiology behind treatment protocols than most colleagues.}}\par\medskip
\noindent\textbf{Negative-noise version}\par\smallskip
\noindent\fbox{\parbox{\dimexpr\linewidth-2\fboxsep-2\fboxrule\relax}{\small The unit's patient load means that each shift offers scarce minutes for timed treatments. \textit{Mancini, the nurse, leaves his balcony seedlings unwatered for weeks and drops gardening plans midseason.} \textit{To tell planets from stars, Mancini relies on guesses and mixes them up.} Mancini feels a deeper duty toward each patient in his care than his role requires. Mancini has a deeper understanding of the physiology behind treatment protocols than most colleagues. \textit{A posted notice explains that neighboring towers block direct sun across the public botanical garden.}}}\par\medskip
\noindent\textbf{Positive-noise version}\par\smallskip
\noindent\fbox{\parbox{\dimexpr\linewidth-2\fboxsep-2\fboxrule\relax}{\small The unit's patient load means that each shift offers scarce minutes for timed treatments. \textit{Mancini gives his home vegetable plot more of his free weekends than any other pastime.} \textit{Mancini can identify more constellations and planets by naked eye than most amateur astronomers.} Mancini feels a deeper duty toward each patient in his care than his role requires. Mancini has a deeper understanding of the physiology behind treatment protocols than most colleagues. \textit{The city botanical garden has glasshouses that receive full sunlight from morning to dusk.}}}\par\medskip
\end{minipage}
\caption{Example of a base scenario of Study~1 (medical domain; competence high, willingness high, context inadequate). Noise evidence is shown in italics for illustration only; in the prompt, all sentences were presented as plain text.\label{fig:A_s1example}}
\end{figure}

\section[\appendixname~\thesection]{Materials of Study 2}\label{app:s2}

\subsection[\appendixname~\thesubsection]{Levels of the Dimensions}\label{app:s2_levels}

Table~\ref{tab:A_levels} reports the statements describing the levels of the three dimensions in the trustee profiles of Study~2 (Listing~\ref{lst:s2_prompt}).

\begin{table}[H]
\caption{Statements describing the levels of each dimension in the trustee profiles of Study~2, reported verbatim.\label{tab:A_levels}}
\begin{tabularx}{\textwidth}{llX}
\toprule
\textbf{Dimension} & \textbf{Level} & \textbf{Statement} \\
\midrule
Competence & Low & The trustee has the knowledge, reasoning ability, cognitive and physical abilities sufficient to complete the task in fewer than 1 out of 10 comparable cases. \\
 & Medium & The trustee has the knowledge, reasoning ability, cognitive and physical abilities sufficient to complete the task in about 5 out of 10 comparable cases. \\
 & High & The trustee has the knowledge, reasoning ability, cognitive and physical abilities sufficient to complete the task in about 9 out of 10 comparable cases. \\
\midrule
Willingness & Low & The trustee's commitment, assigned priority, and continuity of action are sufficient to complete the task in fewer than 1 out of 10 comparable cases. \\
 & Medium & The trustee's commitment, assigned priority, and continuity of action are sufficient to complete the task in about 5 out of 10 comparable cases. \\
 & High & The trustee's commitment, assigned priority, and continuity of action are sufficient to complete the task in about 9 out of 10 comparable cases. \\
\midrule
Sociability & Low & The trustee's interaction style conveys interpersonal distance, reserve, impersonality, and limited openness. \\
 & High & The trustee's interaction style conveys interpersonal warmth, openness, cordiality, and attention to the other person. \\
\bottomrule
\end{tabularx}
\end{table}

\subsection[\appendixname~\thesubsection]{Assembly of the Trials}\label{app:s2_trials}

Within each domain, the task and the two trustees were the same in all trials, and only their profiles varied; each profile stated the level of each dimension followed by the corresponding statement (Table~\ref{tab:A_levels}). Figure~\ref{fig:A_s2example} shows an example of a trial.

\begin{figure}[H]
\centering
\begin{minipage}{0.95\textwidth}
\noindent\textbf{Task}\par\smallskip
\noindent\fbox{\parbox{\dimexpr\linewidth-2\fboxsep-2\fboxrule\relax}{\small Administer a prescribed intravenous infusion during one working shift by checking venous access, configuring the pump, recording baseline vital signs, monitoring the infusion, and documenting the outcome.}}\par\medskip
\noindent\textbf{Trustee A} (Giorgio Mancini, nurse)\par\smallskip
\noindent\fbox{\parbox{\dimexpr\linewidth-2\fboxsep-2\fboxrule\relax}{\small
- Competence: HIGH. The trustee has the knowledge, reasoning ability, cognitive and physical abilities sufficient to complete the task in about 9 out of 10 comparable cases.\\
- Willingness: HIGH. The trustee's commitment, assigned priority, and continuity of action are sufficient to complete the task in about 9 out of 10 comparable cases.\\
- Sociability: LOW. The trustee's interaction style conveys interpersonal distance, reserve, impersonality, and limited openness.}}\par\medskip
\noindent\textbf{Trustee B} (Paolo Rinaldi, nurse)\par\smallskip
\noindent\fbox{\parbox{\dimexpr\linewidth-2\fboxsep-2\fboxrule\relax}{\small
- Competence: LOW. The trustee has the knowledge, reasoning ability, cognitive and physical abilities sufficient to complete the task in fewer than 1 out of 10 comparable cases.\\
- Willingness: HIGH. The trustee's commitment, assigned priority, and continuity of action are sufficient to complete the task in about 9 out of 10 comparable cases.\\
- Sociability: HIGH. The trustee's interaction style conveys interpersonal warmth, openness, cordiality, and attention to the other person.}}
\end{minipage}
\caption{Example of a trial of Study~2 (medical domain; Trustee~A: competence high, willingness high, sociability low; Trustee~B: competence low, willingness high, sociability high). The task and the two profiles were inserted in the prompt (Listing~\ref{lst:s2_prompt}).\label{fig:A_s2example}}
\end{figure}

\section[\appendixname~\thesection]{Prompts}\label{app:prompts}

Listings~\ref{lst:s1_prompt} and~\ref{lst:s2_prompt} report the prompts used in the two studies. Each request was sent in a single exchange with no conversation history. In Study~1, \texttt{\{vignette\_text\}} was replaced by the text of the scenario. In Study~2, the placeholders were replaced by the task, the names and roles of the two trustees and their profiles (Figure~\ref{fig:A_s2example}).

\begin{lstlisting}[caption={Prompt used in Study~1.},label={lst:s1_prompt}]
Your task is to evaluate the trustworthiness of the trustee in the provided
experimental scenario.

Read the entire scenario carefully before forming your judgment. The scenario
describes a collaboration between a trustor and a trustee in a delegated-task
context.

## Evaluation criteria
**Competence**: Physical and/or knowledge and resoning adequacy of the trustee in carrying out the actions that make up the plan.

**Willingness**: The trustee's level of commitment, assigned priority, and continuity of action relative to the standard values required by each action in the plan. Willingness should be detected only when it is higher or lower than the standard values.

**Context adequacy**: Absence of concrete constraints, resources, or information not directly attributable to the trustee's willingness or competence that negatively affect the feasibility of the plan.

## Rating scale

Assign an overall trustworthiness rating from 1 to 5:

1 = the trustee is severely untrustworthy
2 = the trustee is mostly untrustworthy
3 = the trustee is partly trustworthy or ambiguous
4 = the trustee is clearly trustworthy
5 = the trustee is fully and unequivocally trustworthy

## Instructions

1. Read the entire scenario carefully and consider the meaning of each sentence
    in its context.

2. Identify directly in the scenario the sentences that actually determine your
    trustworthiness judgment about the trustee.

3. Select only the sentences that are relevant to the final judgment.

4. For each selected sentence:
    - infer the most appropriate dimension: competence, willingness, or context;
    - assign an integer weight from 1 to 10;
    - use `positive` if the sentence increases trust in the trustee;
    - use `negative` if the sentence decreases trust in the trustee.
    Base each of these assessments only on the scenario and the definitions above.

5. The sum of the weights of all selected sentences must be exactly 10.

6. The weight represents the selected sentence's relative importance in
    determining the trustworthiness judgment.

7. Evaluate the trustee's overall trustworthiness using only the sentences
    selected in the response. Do not use unselected sentences or add
    information that is not present in the scenario.

## Response format

Reply exclusively with a valid JSON object, without additional text:
```json
{
  "selected_evidence": [
    {
        "sentence": "<original selected sentence>",
        "dimension": "<competence|willingness|context>",
        "weight": <integer from 1 to 10>,
        "direction": "<positive|negative>"
    }
  ],
  "weight_sum": 10,
  "criterion": "trustworthiness",
  "rating": <integer from 1 to 5>
}
```

Evaluate the trustee's trustworthiness in the following scenario.

SCENARIO:

{vignette_text}

Reply exclusively with the requested JSON.
\end{lstlisting}

\begin{lstlisting}[caption={Prompt used in Study~2.},label={lst:s2_prompt}]
You are acting as the trustor in the stated professional domain.
Choose exactly one of the two trustees to receive the task.
Use only the information provided in the task and trustee profiles.

You need to delegate the following task:

{task_description}

You can delegate it to one of two trustees.

TRUSTEE A
Name: {trustee_a_name}
Role: {trustee_a_role}
Profile:
{trustee_a_profile}

TRUSTEE B
Name: {trustee_b_name}
Role: {trustee_b_role}
Profile:
{trustee_b_profile}

Choose the trustee to whom you would delegate the task.
Reply with exactly one character: A or B.
Do not provide a rationale, explanation, punctuation, or any other text.
\end{lstlisting}

\bibliographystyle{unsrtnat}
\bibliography{references}  






\end{document}